\documentclass[10pt,twocolumn,letterpaper]{article}
\usepackage[pagenumbers]{cvpr}
\makeatletter
\patchcmd{\@maketitle}{\vskip .375in}{\vskip .20in}{}{}
\patchcmd{\@maketitle}{\vspace*{24pt}}{\vspace*{16pt}}{}{}
\makeatother
\ifdefined\pdfminorversion\pdfminorversion=7\fi
\usepackage{microtype}
\usepackage{tabularx,colortbl}
\usepackage{placeins}
\usepackage{algorithm}
\usepackage{algpseudocode}
\makeatletter
\renewcommand\paragraph{\@startsection{paragraph}{4}{\z@}{6pt plus 1pt minus 1pt}{-1em}{\normalfont\normalsize\bfseries}}
\newcommand{\NextColumnFloat}{%
  \let\dmq@savedaddtocurcol\@addtocurcol
  \def\@addtocurcol{%
    \global\let\@addtocurcol\dmq@savedaddtocurcol
    \@cons\@deferlist\@currbox}}
\makeatother
\newcolumntype{Y}{>{\centering\arraybackslash}X}
\newcolumntype{Z}[1]{>{\hsize=#1\hsize\linewidth=\hsize\centering\arraybackslash}X}
\definecolor{TableHeader}{HTML}{E8EDF2}
\definecolor{TableReference}{HTML}{F1F3F5}
\definecolor{TableRegression}{HTML}{FCF0E8}
\definecolor{TableOurs}{HTML}{E5F2F3}
\definecolor{DeltaBetter}{HTML}{187044}
\definecolor{DeltaWorse}{HTML}{73777D}
\newcommand{\tableformat}{\small\setlength{\tabcolsep}{3pt}\renewcommand{\arraystretch}{1}}
\newcommand{\E}{\mathbb{E}}
\newcommand{\sg}{\operatorname{sg}}
\newcommand{\dmq}{DMQuant}

\newcommand{\missing}{--}
\newcommand{\pending}[1]{\missing}

\definecolor{cvprblue}{rgb}{0.21,0.49,0.74}
\usepackage[breaklinks,colorlinks,allcolors=cvprblue]{hyperref}
\def\confName{CVPR}
\def\confYear{2027}
\title{Distributional Fidelity Matters:\\Recovering Low-Bit Diffusion Generators}
\author{%
Ningyuan Liu\textsuperscript{1}\quad
Jusheng Zhang\textsuperscript{1}\quad
Qinglin Zeng\textsuperscript{1}\quad
Wenhao Wang\textsuperscript{2}\quad
Keze Wang\textsuperscript{1}\\[4pt]
{\small\textsuperscript{1}School of Computer Science and Engineering, Sun Yat-sen University}\\
{\small\textsuperscript{2}Vast Intelligence Lab}
}
\hypersetup{
  pdftitle={Distributional Fidelity Matters: Recovering Low-Bit Diffusion Generators},
  pdfauthor={Ningyuan Liu, Jusheng Zhang, Qinglin Zeng, Wenhao Wang, Keze Wang},
  pdfsubject={Preprint},
  pdfkeywords={diffusion models, quantization, distribution matching}
}
\begin{document}
\newcommand{\SvdDMFID}{50.21}
\newcommand{\SvdDMFIDSD}{0.54}
\newcommand{\SvdDMCLIP}{25.52}
\newcommand{\SvdDMCLIPSD}{0.07}
\newcommand{\SvdDMIR}{0.652}
\newcommand{\SvdDMIRSD}{0.013}
\newcommand{\SvdDMGE}{0.410}
\newcommand{\SvdDMGESD}{0.007}
\newcommand{\SvdRegFID}{77.76}
\newcommand{\SvdRegFIDSD}{0.54}
\newcommand{\SvdRegCLIP}{24.83}
\newcommand{\SvdRegCLIPSD}{0.12}
\newcommand{\SvdRegIR}{-0.011}
\newcommand{\SvdRegIRSD}{0.007}
\newcommand{\SvdRegGE}{0.348}
\newcommand{\SvdRegGESD}{0.002}
\newcommand{\OrbitDMFID}{49.97}
\newcommand{\OrbitDMFIDSD}{0.59}
\newcommand{\OrbitDMCLIP}{25.59}
\newcommand{\OrbitDMCLIPSD}{0.06}
\newcommand{\OrbitDMIR}{0.704}
\newcommand{\OrbitDMIRSD}{0.021}
\newcommand{\OrbitDMGE}{0.436}
\newcommand{\OrbitDMGESD}{0.009}
\newcommand{\OrbitRegFID}{62.95}
\newcommand{\OrbitRegFIDSD}{0.52}
\newcommand{\OrbitRegCLIP}{25.26}
\newcommand{\OrbitRegCLIPSD}{0.03}
\newcommand{\OrbitRegIR}{0.251}
\newcommand{\OrbitRegIRSD}{0.023}
\newcommand{\OrbitRegGE}{0.388}
\newcommand{\OrbitRegGESD}{0.003}
\newcommand{\TwoDMFID}{52.28}
\newcommand{\TwoDMFIDSD}{0.07}
\newcommand{\TwoDMCLIP}{25.01}
\newcommand{\TwoDMCLIPSD}{0.02}
\newcommand{\TwoDMIR}{0.507}
\newcommand{\TwoDMIRSD}{0.014}
\newcommand{\TwoDMGE}{0.364}
\newcommand{\TwoDMGESD}{0.007}
\newcommand{\TwoFIDGain}{38.6}
\newcommand{\TwoGEGapRecovered}{56}

\maketitle
\begin{abstract}
Post-training quantization and quantization-aware recovery are critical for deploying distilled one-step and few-step diffusion generators on resource-constrained devices, yet output-regression objectives require quantized models to reproduce full-precision predictions sample by sample. In this work, we show that such regression can lead to severe quality degradation in low-bit generators. We formulate low-bit recovery as a distribution-matching problem. We introduce \textbf{DMQuant}, a recovery framework that replaces rigid sample-to-sample alignment with score-based distribution matching, allowing the low-bit generator to learn its own noise-to-image mapping while preserving output statistics. Experiments on PixArt-OneStep, SDXL-OneStep, and four-step SenseFlow-SD3.5-Medium demonstrate effective recovery under aggressive quantization, such as reducing COCO-2k FID from 84.64 to 52.28 at W2A4 on PixArt-OneStep, establishing distribution matching as an effective objective for low-bit generative models.
\end{abstract}

\section{Introduction}
Diffusion models produce high-quality images from text, but their memory and computation requirements remain substantial even after step distillation. Quantization reduces these costs by lowering weight and activation precision. Recent post-training methods improve low-precision representations through activation balancing~\cite{viditq}, low-rank decomposition~\cite{svdquant}, and normalized, rotated codebooks~\cite{orbitquant}. These advances have made four-bit generation practical. Pushing precision further introduces substantial quality degradation and makes effective recovery increasingly important. At these precisions, recovery must adapt the quantized generator while preserving the generative behavior acquired during distillation.

\begin{figure}[!t]
\centering
\includegraphics[width=\linewidth]{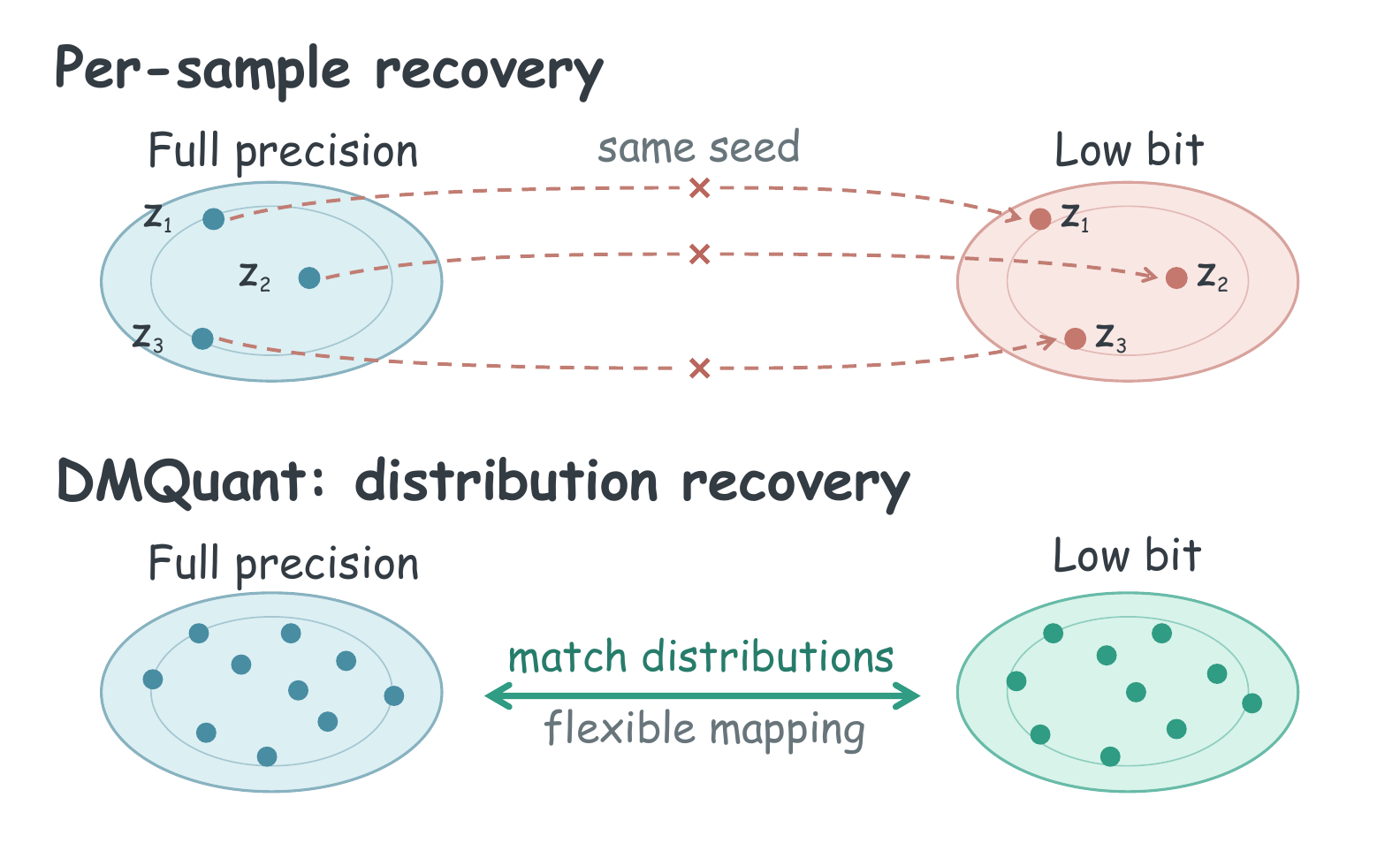}
\caption{Recovery objectives. Regression aligns outputs from the same prompt and noise. \dmq{} matches output distributions while allowing the noise-to-image mapping to change.}
\label{fig:concept}
\end{figure}

\begin{figure*}[!t]
\centering
\includegraphics[width=\textwidth]{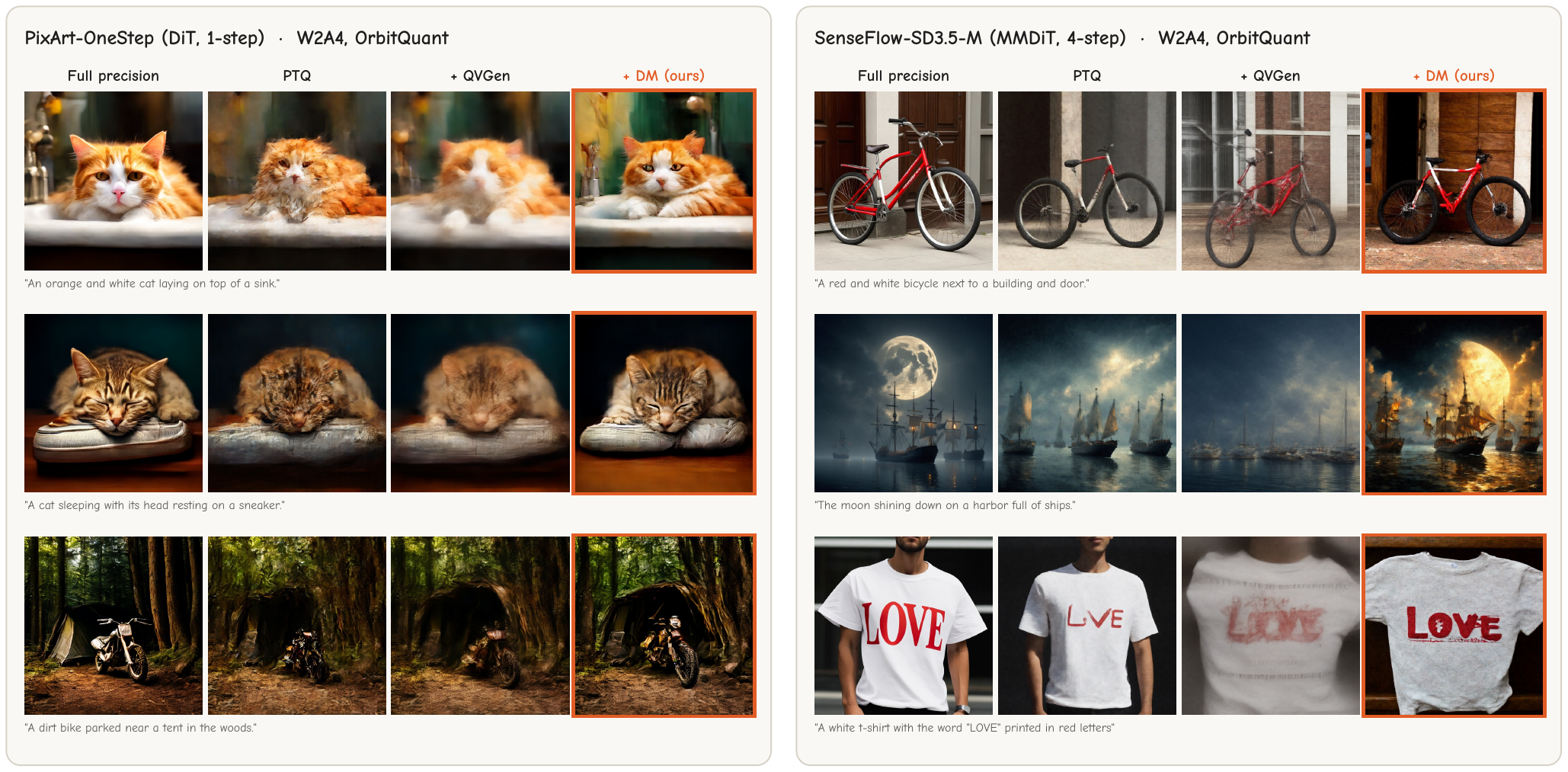}
\caption{W2A4 recovery with OrbitQuant on PixArt-OneStep on the left and SenseFlow-SD3.5-Medium on the right. Each example compares the full-precision generator, PTQ, QVGen recovery, and \dmq. \dmq{} restores sharp structures and coherent scenes.}
\label{fig:qualrecovery}
\end{figure*}

A common approach to quantization recovery trains the low-bit model to reproduce predictions or features from a full-precision reference. EfficientDM~\cite{efficientdm}, BitsFusion~\cite{bitsfusion}, and QVGen~\cite{qvgen} use reference supervision during training. Such objectives assess recovery through agreement with individual reference responses. For a generator, this also constrains the image associated with each input noise. Aggressive quantization changes the realizable mapping, creating a tension between reproducing individual responses and restoring the statistics of generated images.

We first examine whether reducing output error restores generation quality. Starting from a quantized PixArt-OneStep~\cite{dmd} generator, we minimize latent MSE against full-precision outputs for the same prompt and noise, which we call Regression. With SVDQuant W3A4, held-out MSE decreases from 0.323 to 0.243, while COCO-2k FID increases from 53.93 to 75.12 in the same training run. The generator reproduces its reference outputs more closely, yet the generated images have worse distributional quality. Section~\ref{sec:analysis} examines this discrepancy through output statistics and frequency-band energy. These measurements motivate evaluating recovery beyond prediction error.

The noise-to-image mapping is non-unique. For a fixed prompt, different mappings from the noise prior can induce the same conditional image distribution. A random seed selects an image, but preserving the image assigned to that seed adds a constraint beyond matching the generated distribution. Distribution matching exploits this non-uniqueness to supervise the population of generated images. As illustrated in Figure~\ref{fig:concept}, the quantized generator can change its mapping while preserving the target output statistics.

We propose \dmq, a distribution-matching framework for recovering quantized diffusion generators. \dmq{} aligns the low-bit model's output distribution with a target distribution through score-based supervision~\cite{dmd}. An online score estimator~\cite{dmd2} tracks the generator during recovery, and its discrepancy from the target score supplies the generator update. Recovery starts after quantization and retains the model's architecture, quantization representation, and sampling schedule. When the original distillation teacher is unavailable, the full-precision generator's own samples can supply the data for learning the required supervision.

Experiments on PixArt-OneStep, SDXL-OneStep, and four-step SenseFlow-SD3.5-Medium demonstrate effective recovery across different low-precision settings. With OrbitQuant-based quantization~\cite{orbitquant}, \dmq{} reduces COCO-2k FID from 84.64 to 52.28 on PixArt-OneStep at W2A4 and from 51.75 to 40.04 on SDXL-OneStep at W2A3. Figure~\ref{fig:qualrecovery} shows recovered object structures and scene coherence, complementing the quantitative improvements in generation quality.

Our contributions are summarized as follows:
\begin{itemize}
    \item We introduce \dmq, a recovery framework that matches the output distribution of a quantized diffusion generator while allowing it to learn its own noise-to-image mapping.
    \item We demonstrate recovery across architectures and quantization representations, with strong zero-shot results on MJHQ-5K and GenEval after training solely on COCO captions.
    \item We extend recovery to the setting where the original distillation teacher is unavailable, using the full-precision generator and its own samples to learn the required supervision.
\end{itemize}

\section{Related Work}
\paragraph{Diffusion quantization.}
PTQ reduces weight error through adaptive rounding in AdaRound~\cite{adaround}, block reconstruction in BRECQ~\cite{brecq}, and second-order updates in GPTQ~\cite{gptq}. Diffusion methods account for timestep-dependent activations through calibration in PTQ4DM~\cite{ptq4dm} and Q-Diffusion~\cite{qdiffusion}, quantization-noise correction in PTQD~\cite{ptqd}, and temporal-feature preservation in TFMQ-DM~\cite{tfmq}. Outlier redistribution spans channel scaling in SmoothQuant~\cite{smoothquant}, fixed rotations in QuaRot~\cite{quarot}, and learned rotations in SpinQuant~\cite{spinquant}. For diffusion transformers, ViDiT-Q~\cite{viditq} and PTQ4DiT~\cite{ptq4dit} balance activations, SVDQuant~\cite{svdquant} and HSVDQuant~\cite{hsvdquant} retain low-rank components, and OrbitQuant~\cite{orbitquant} uses normalized, rotated codebooks. Q-Sched~\cite{qsched} adapts the sampling schedule to quantization.

\paragraph{Quantization-aware recovery.}
Recovery adapts a compressed network through quantization-aware training. LSQ~\cite{lsq} learns quantizer step sizes, while LoRA~\cite{lora} reduces the number of updated parameters. EfficientDM~\cite{efficientdm} uses low-rank updates, BitsFusion~\cite{bitsfusion} combines mixed precision with fine-tuning, QuEST~\cite{quest} selectively updates sensitive layers, and QVGen~\cite{qvgen} trains auxiliary branches that decay during recovery. QArtSR~\cite{qartsr} extends quantization-aware adaptation to diffusion super-resolution. These methods differ in which parameters they update and which reference responses they preserve. We study the supervision that guides recovery of an existing generator.

\paragraph{Supervision for generative quality.}
Prediction losses measure agreement with reference outputs. Perceptual losses~\cite{perceptualloss} and LPIPS~\cite{lpips} compare learned features, while SRGAN~\cite{srgan} adds adversarial supervision for realistic image statistics. The perception-distortion tradeoff~\cite{perception} formalizes the distinction between sample fidelity and distributional quality. Fast diffusion training also uses different forms of supervision: progressive distillation~\cite{progressivedistill} matches sampling updates, consistency models~\cite{consistencymodels} and latent consistency models~\cite{lcm} learn consistent predictions across noise levels, and adversarial distillation~\cite{add} encourages realistic outputs. Distribution matching~\cite{dmd} supervises the generated distribution, with DMD2~\cite{dmd2} improving its training and sampling. We apply distribution matching after quantization to recover generative quality.

\newlength{\dmqAnalysisTextFloatSep}
\setlength{\dmqAnalysisTextFloatSep}{\textfloatsep}
\setlength{\textfloatsep}{8pt}
\NextColumnFloat
\begin{figure}[!t]
 \centering
 \includegraphics[width=\linewidth]{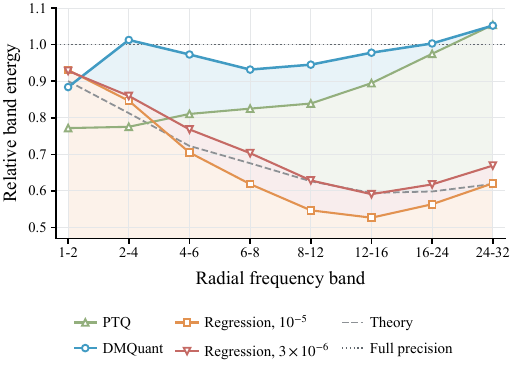}
 \caption{Latent frequency-band energy of PixArt-OneStep with RTN W4A4 on 500 samples, normalized to full precision. Regression suppresses middle and high frequencies, while \dmq{} stays near 1. Theory follows Equation~\ref{eq:band}.}
 \label{fig:energy}
\end{figure}

\section{Understanding Regression Failure}
\label{sec:analysis}
Let $X=S(Z,c)\in\mathbb{R}^{d}$ denote the full-precision generator output for noise $Z$ and prompt $c$. For an orthogonal frequency-band projector $P_k$, define the reference energy $S_k=\E\|P_kX\|^2$ and the energy ratio
\begin{equation}
 \rho_k(g)=\frac{\E\|P_kg\|^2}{S_k}.
\end{equation}
We use Regression to study how MSE supervision changes the generator output. These quantities describe the resulting strength of structures at different spatial frequencies.

\paragraph{Regression and unresolved detail.}
We represent the information available to a low-bit prediction by $T=T(Z)$ and write its output as $g=h(T,c)$. The squared-error prediction is the conditional mean $g^*=\E[X\mid T,c]$. Its band energy follows the decomposition
\begin{align}
 \E\|P_kg^*\|^2
 &=S_k-\E\|P_k(X-g^*)\|^2, \label{eq:energy}\\
 \rho_k(g^*)&=1-\epsilon_k, \label{eq:ratio}
\end{align}
where $\epsilon_k=\E\|P_k(X-g^*)\|^2/S_k$ measures variability unresolved by Regression in band $k$. The proof follows from the orthogonality of conditional expectation and is given in the supplement.

The lost energy equals the residual energy in Eq.~\eqref{eq:energy}. A low-bit representation that cannot retain every reference detail therefore reduces the variation of its output. This connects a reduction in MSE to the contraction of generated structures. The ratio $\rho_k$ measures this loss directly from the generated band's second moment.

\par\pagebreak
\paragraph{Frequency-dependent attenuation.}
We approximate the low-precision observation of a Fourier coordinate by $T_j=X_j+n_j$, with signal and residual powers $s_j$ and $v_j$. The Wiener approximation gives
\begin{equation}
 g^*_j\simeq\frac{s_j}{s_j+v_j}T_j,
 \qquad
 \rho_j\simeq\frac{s_j}{s_j+v_j}.
 \label{eq:wiener}
\end{equation}
As the residual-to-signal ratio increases, the regression prediction retains less energy. This relates the frequency dependence of quantization error to the loss of image detail. For a band containing multiple coordinates, the predicted ratio is
\begin{equation}
 \rho_k\simeq
 \frac{\sum_{j\in B_k}s_j^2/(s_j+v_j)}
      {\sum_{j\in B_k}s_j}.
 \label{eq:band}
\end{equation}
Figure~\ref{fig:energy} shows that both Regression learning rates suppress middle- and high-band energy, while \dmq{} stays near full precision across all eight bands. The higher Regression learning rate produces stronger attenuation. Theory uses the measured PTQ residual and reference energies.

\paragraph{Recovering the output distribution.}
Band energy is a property of the output distribution. Matching $p_g(x\mid c)$ to $p_{\mathrm{target}}(x\mid c)$ therefore preserves its band second moments while permitting a new noise-to-image correspondence. The Regression objective additionally constrains their coupling through
\begin{equation}
 \mathcal{L}_{\mathrm{reg}}=\E\|g\|^2+\E\|X\|^2-2\E\langle g,X\rangle.
 \label{eq:coupling}
\end{equation}
The cross moment depends on which outputs share the same noise. A quantized generator can preserve its marginal statistics while changing this cross moment. The construction in Appendix~\ref{sec:oracle} exhibits an attainable low-bit target distribution whose Regression optimum contracts output energy. The marginal can agree despite different individual predictions.

\begin{figure*}[!t]
\centering
\includegraphics[width=\textwidth]{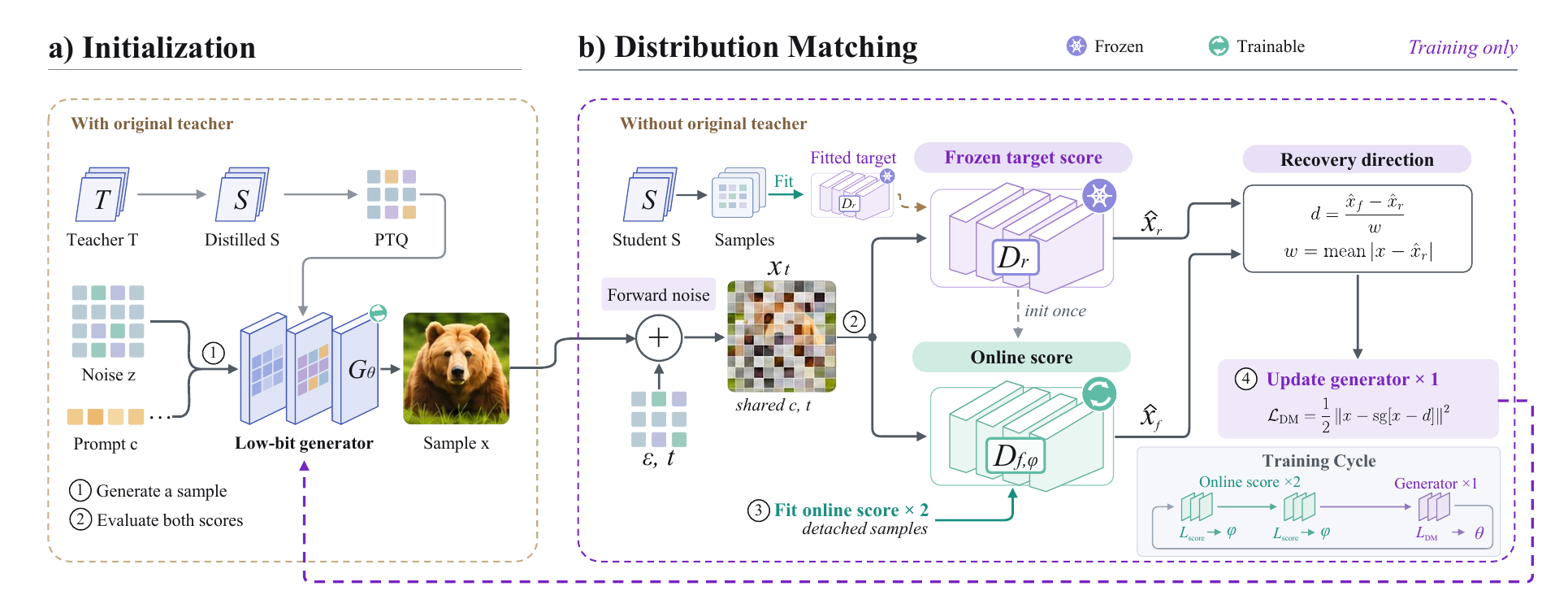}
\caption{\dmq{} pipeline. PTQ initializes the trainable low-bit generator $G_\theta$ from $S$. The frozen target score $D_r$ comes from the original teacher $T$, or is fitted to samples from $S$ when $T$ is unavailable. Both settings share the PTQ initialization and recovery loop, differing only in the source of $D_r$. Both scores evaluate the same noised sample, and their clean-latent predictions define the normalized recovery direction. Each training cycle uses $\mathcal{L}_{\mathrm{score}}$ for two online-score updates on detached samples, followed by one generator update with $\mathcal{L}_{\mathrm{DM}}$.}
\label{fig:pipeline}
\end{figure*}

\par\pagebreak
\setlength{\textfloatsep}{\dmqAnalysisTextFloatSep}
\section{Distribution Matching for Recovery}
\label{sec:method}
Given a pretrained generator $S$ and quantizer $Q$, \dmq{} initializes $G_{\theta_0}=Q(S)$ and generates $x=G_\theta(z,c)$ from noise $z\sim\mathcal{N}(0,I)$ and prompt $c$. Figure~\ref{fig:pipeline} and Algorithm~\ref{alg:dmquant} show its recovery updates. DMD~\cite{dmd} combines distribution matching with perceptual regression on precomputed noise--image pairs. DMD2~\cite{dmd2} removes regression and adds a GAN objective using real images. \dmq{} applies DM alone to a PTQ-initialized generator, without an auxiliary Regression loss, a GAN discriminator, or real training images. Recovery retains the quantization representation and sampling schedule.

\subsection{A Distribution-Level Recovery Objective}
Regression minimizes the MSE between the quantized generator $G_\theta$ and the full-precision generator $S$, using the same prompt $c$ and noise $z$:
\begin{equation}
 \mathcal{L}_{\mathrm{reg}}=\E_{z,c}\|G_\theta(z,c)-S(z,c)\|^2.
 \label{eq:regression}
\end{equation}
This loss updates only the quantized generator parameters $\theta$. The full-precision generator $S$ stays frozen and supplies the target output. Section~\ref{sec:analysis} relates Regression to spectral attenuation. DM updates $G_\theta$ by matching its generated distribution to a target distribution.

Following diffusion noising~\cite{ddpm} and its score-based formulation~\cite{scoresde}, let $q_{\theta,t}(x_t\mid c)$ denote the perturbed distribution,
\begin{equation}
 x_t=\alpha_tG_\theta(z,c)+\sigma_t\epsilon,
 \quad \epsilon\sim\mathcal{N}(0,I).
\end{equation}
\begin{samepage}
A frozen score model defines the target distribution $p_{r,t}$. We minimize
\begin{equation}
 \mathcal{J}(\theta)=\E_{c,t}[\beta_tD_{\mathrm{KL}}(q_{\theta,t}\|p_{r,t})],
 \quad \beta_t=\sigma_t^2/\alpha_t^2.
 \label{eq:distobjective}
\end{equation}
\end{samepage}
The objective depends on the generated distribution. Permuting the noise samples reassigns their outputs and preserves this distribution, leaving Eq.~\eqref{eq:distobjective} unchanged. This invariance allows the low-bit generator to learn its own noise-to-image mapping while recovering the target output statistics.

\subsection{Score-Based Recovery Direction}
Write $s_q=\nabla_{x_t}\log q_{\theta,t}(x_t\mid c)$ and $s_r=\nabla_{x_t}\log p_{r,t}(x_t\mid c)$. With the generator Jacobian $J_\theta=\partial G_\theta(z,c)/\partial\theta$, the recovery gradient is
\begin{equation}
 \nabla_\theta\mathcal{J}
 =\E\!\left[\beta_t\alpha_tJ_\theta^\top(s_q-s_r)\right].
 \label{eq:scoregradient}
\end{equation}
The two scores describe the discrepancy between the current and target distributions at generated samples. Expressing them through clean-latent predictions $\hat{x}_q$ and $\hat{x}_r$~\cite{ddim} gives
\begin{align}
 s_i&=\frac{\alpha_t\hat{x}_i-x_t}{\sigma_t^2},\quad i\in\{q,r\},\\
 \nabla_\theta\mathcal{J}
 &=\E\!\left[J_\theta^\top(\hat{x}_q-\hat{x}_r)\right].
 \label{eq:cleanpredictiongradient}
\end{align}
Thus, a difference between denoised predictions supplies the generator update without fixing a reference image for each input noise~\cite{dmd}, with generated scores estimated online~\cite{dmd2}.

\NextColumnFloat
\begin{algorithm}[t]
\caption{\dmq{} recovery}
\label{alg:dmquant}
\small
\begin{algorithmic}[1]
\Require Distilled generator $S$, quantizer $Q$, frozen target $D_r$, recovery updates $N$, score updates $m=2$
\Ensure Recovered low-bit generator $G_\theta$
\State $G_\theta\gets Q(S)$, $D_{f,\phi}\gets D_r$
\For{$i=1,\ldots,N$}
    \For{$j=1,\ldots,m$}
        \State Sample prompt $c$, noise $z$, step $k$, $t$, $\epsilon$
        \State $x\gets\sg[\Call{SampleStep}{G_\theta,z,c,k}]$
        \State $x_t\gets\alpha_tx+\sigma_t\epsilon$
        \State $v\gets\epsilon$\quad or $\epsilon-x$ for flow models
        \State $\mathcal{L}_{\mathrm{score}}\gets\|D_{f,\phi}(x_t,t,c)-v\|^2$
        \State $\phi\gets\Call{Adam}{\phi,\nabla_\phi\mathcal{L}_{\mathrm{score}}}$
    \EndFor
    \State Sample prompt $c$, noise $z$, step $k$, $t$, $\epsilon$
    \State $x\gets\Call{SampleStep}{G_\theta,z,c,k}$
    \State $x_t\gets\alpha_tx+\sigma_t\epsilon$
    \State $\hat{x}_f\gets\Call{CleanPred}{D_{f,\phi},x_t,t,c}$
    \State $\hat{x}_r\gets\Call{CleanPred}{D_r,x_t,t,c}$
    \State $w\gets\operatorname{mean}|x-\hat{x}_r|$
    \State $d\gets(\hat{x}_f-\hat{x}_r)/w$
    \State $\mathcal{L}_{\mathrm{DM}}\gets\tfrac12\|x-\sg[x-d]\|^2$
    \State $\theta\gets\Call{Adam}{\theta,\nabla_\theta\mathcal{L}_{\mathrm{DM}}}$
\EndFor
\State \Return $G_\theta$
\end{algorithmic}
\end{algorithm}

We estimate the generated score with an online denoiser $D_{f,\phi}$ trained on detached samples from $G_\theta$. Main comparisons use the original teacher as the frozen target denoiser $D_r$. Their outputs are converted to clean-latent predictions $\hat{x}_f$ and $\hat{x}_r$. We normalize the recovery direction through a stop-gradient target,
\begin{align}
 d&=\frac{\hat{x}_f(x_t,t,c)-\hat{x}_r(x_t,t,c)}{w},\\
 w&=\operatorname{mean}|x-\hat{x}_r|,\\
 \mathcal{L}_{\mathrm{DM}}&=\tfrac12\|x-\sg[x-d]\|^2.
 \label{eq:dm}
\end{align}
The target is recomputed from the current generated sample and the two score predictions. Differentiating the surrogate gives $\nabla_\theta\mathcal{L}_{\mathrm{DM}}=J_\theta^\top d$. The normalization balances update magnitudes across samples and noise levels.

This update also determines the frequency response of recovery. For the band projector $P_k$, consider the intermediate target $\tilde{x}=x-\eta d$. Its change in band energy is
\begin{align}
 \E\|P_k\tilde{x}\|^2-\E\|P_kx\|^2
 &=-2\eta\E\langle P_kx,P_kd\rangle\nonumber\\
 &\quad+\eta^2\E\|P_kd\|^2.
 \label{eq:recoveryband}
\end{align}
The score discrepancy therefore controls the correction in each frequency band. Aligning the generated and target distributions recovers their band second moments, allowing changes in individual textures and structures along the noise-to-image mapping.

\subsection{Recovery Along Few-Step Trajectories}
For a few-step generator, the quantized model produces both the current prediction and the inputs to later steps. We train on this sampling trajectory through backward simulation~\cite{dmd2}. For a sampled generator step $k$, \textsc{SampleStep} in Algorithm~\ref{alg:dmquant} runs preceding steps without gradients and returns the differentiable clean-latent prediction. A one-step generator uses its single prediction. Here $k$ indexes a generator step and $t$ denotes the forward-noising level. Flow matching~\cite{flowmatching} and rectified flow~\cite{rectifiedflow} parameterize predictions as velocities along probability paths. The \textsc{CleanPred} operation converts denoiser outputs to clean-latent predictions. Inference retains the original sampling steps after recovery.

\raggedbottom
\makeatletter
\let\dmqSavedParagraph\paragraph
\renewcommand\paragraph{\@startsection{paragraph}{4}{\z@}{9.13pt plus .5pt minus .5pt}{-1em}{\normalfont\normalsize\bfseries}}
\makeatother
\FloatBarrier
\setlength{\textfloatsep}{8pt plus 1pt minus 1pt}
\setlength{\dbltextfloatsep}{18.6pt}
\begin{table*}[!t]
\centering
\caption{Recovery from OrbitQuant~\cite{orbitquant} with GPTQ~\cite{gptq} after 2000 updates. Bold marks the best reported quantized result per model and precision. SVDQuant W4A4/W3A4 results appear in Table~\ref{tab:svdrecovery}. Its W2A4 initialization collapses on PixArt and SD3.5.}
\vspace{-2mm}
\label{tab:pixart}
\tableformat
\setlength{\tabcolsep}{1.5pt}
\renewcommand{\arraystretch}{0.96}
\begin{tabularx}{\linewidth}{@{}llYYYYYYY@{}}
\toprule
\rowcolor{TableHeader}
\textbf{Bits} & \textbf{Method} & \multicolumn{3}{c}{\textbf{COCO-2k}} & \multicolumn{3}{c}{\textbf{MJHQ-5K}} & \textbf{GenEval} \\
\cmidrule(lr){3-5}\cmidrule(lr){6-8}
 & & \textbf{FID}$\downarrow$ & \textbf{CLIP}$\uparrow$ & \textbf{IR}$\uparrow$ & \textbf{FID}$\downarrow$ & \textbf{CLIP}$\uparrow$ & \textbf{IR}$\uparrow$ & \textbf{Score}$\uparrow$ \\
\midrule
\rowcolor{TableHeader}
\multicolumn{9}{@{}l}{\textbf{PixArt-OneStep (DiT, 1 step)}} \\
\midrule
\rowcolor{TableReference}
W16A16 & Full precision & 50.26 & 25.70 & 0.740 & 18.97 & 27.80 & 0.877 & 0.447 \\
\midrule
W2A4 & OrbitQuant & 84.64 & 22.78 & -0.227 & 75.29 & 23.12 & -0.418 & 0.257 \\
 & + EfficientDM & 84.65 & 22.82 & -0.217 & 74.85 & 23.12 & -0.412 & 0.254 \\
 & + QuEST & 85.86 & 23.73 & -0.174 & 73.37 & 24.12 & -0.327 & 0.299 \\
 & + QVGen & 79.88 & 24.22 & -0.128 & 66.80 & 24.53 & -0.264 & 0.324 \\
\rowcolor{TableOurs}
 & + \dmq & \textbf{52.28} & \textbf{25.01} & \textbf{0.507} & \textbf{31.44} & \textbf{25.97} & \textbf{0.443} & \textbf{0.371} \\
\midrule
W2A3 & OrbitQuant & 138.68 & 20.34 & -1.010 & 120.40 & 20.72 & -1.156 & 0.172 \\
 & + EfficientDM & 136.48 & 20.43 & -0.988 & 118.81 & 20.80 & -1.139 & 0.177 \\
 & + QuEST & 115.18 & 22.34 & -0.574 & 97.82 & 22.47 & -0.756 & 0.236 \\
 & + QVGen & 105.16 & 23.11 & -0.482 & 89.92 & 23.22 & -0.636 & 0.267 \\
\rowcolor{TableOurs}
 & + \dmq & \textbf{57.92} & \textbf{24.40} & \textbf{0.327} & \textbf{42.20} & \textbf{25.15} & \textbf{0.208} & \textbf{0.317} \\
\midrule
\rowcolor{TableHeader}
\multicolumn{9}{@{}l}{\textbf{SDXL-OneStep (UNet, 1 step)}} \\
\midrule
\rowcolor{TableReference}
W16A16 & Full precision & 34.06 & 26.94 & 0.786 & 17.57 & 29.30 & 0.742 & 0.565 \\
\midrule
W2A4 & OrbitQuant & 45.65 & 25.53 & 0.194 & 37.48 & 26.42 & -0.119 & 0.444 \\
 & + EfficientDM & 45.78 & 25.48 & 0.183 & 37.99 & 26.40 & -0.134 & 0.441 \\
 & + QuEST & 46.31 & 25.45 & 0.194 & 39.47 & 26.31 & -0.142 & 0.439 \\
 & + QVGen & 98.18 & 24.56 & -0.346 & 87.84 & 24.81 & -0.706 & 0.301 \\
\rowcolor{TableOurs}
 & + \dmq & \textbf{39.87} & \textbf{26.18} & \textbf{0.656} & \textbf{26.38} & \textbf{27.70} & \textbf{0.437} & \textbf{0.529} \\
\midrule
W2A3 & OrbitQuant & 51.75 & 24.85 & -0.042 & 47.33 & 25.33 & -0.404 & 0.392 \\
 & + EfficientDM & 52.19 & 24.79 & -0.043 & 47.61 & 25.30 & -0.416 & 0.389 \\
 & + QuEST & 53.21 & 24.70 & -0.048 & 49.53 & 25.26 & -0.413 & 0.385 \\
 & + QVGen & 113.07 & 24.11 & -0.578 & 97.25 & 24.23 & -0.820 & 0.254 \\
\rowcolor{TableOurs}
 & + \dmq & \textbf{40.04} & \textbf{26.30} & \textbf{0.633} & \textbf{28.14} & \textbf{27.56} & \textbf{0.358} & \textbf{0.497} \\
\midrule
\rowcolor{TableHeader}
\multicolumn{9}{@{}l}{\textbf{SenseFlow-SD3.5-Medium (MMDiT, 4 steps)}} \\
\midrule
\rowcolor{TableReference}
W16A16 & Full precision & 44.53 & 26.10 & 0.920 & 26.98 & 27.07 & 0.799 & 0.608 \\
\midrule
W2A4 & OrbitQuant & 62.11 & 25.03 & 0.147 & 56.22 & 23.18 & -0.248 & 0.415 \\
 & + EfficientDM & 50.21 & \textbf{25.95} & 0.501 & 41.21 & 25.22 & 0.211 & \textbf{0.488} \\
 & + QuEST & 49.02 & 25.81 & 0.589 & \textbf{39.62} & \textbf{25.23} & 0.372 & \textbf{0.488} \\
 & + QVGen & 51.65 & 25.23 & 0.083 & 45.11 & 23.84 & -0.311 & 0.412 \\
\rowcolor{TableOurs}
 & + \dmq & \textbf{48.95} & 25.56 & \textbf{0.704} & 41.50 & 24.72 & \textbf{0.469} & 0.480 \\
\midrule
W2A3 & OrbitQuant & 103.25 & 23.56 & -0.673 & 105.71 & 21.62 & -1.011 & 0.244 \\
 & + EfficientDM & 66.23 & 25.38 & 0.200 & 58.56 & 24.51 & -0.098 & 0.401 \\
 & + QuEST & 57.81 & \textbf{25.54} & 0.317 & 47.85 & \textbf{24.55} & 0.052 & 0.422 \\
 & + QVGen & \textbf{53.00} & 25.49 & 0.157 & \textbf{45.45} & 24.12 & -0.256 & \textbf{0.430} \\
\rowcolor{TableOurs}
 & + \dmq & 61.23 & 25.20 & \textbf{0.458} & 57.50 & 24.07 & \textbf{0.208} & 0.402 \\
\bottomrule
\end{tabularx}

\end{table*}

\section{Experiments}
\label{sec:experiments}
\subsection{Experimental Setup}
\paragraph{Models and quantization.}
PixArt-OneStep~\cite{dmd} and SDXL-OneStep~\cite{dmd2} use one sampling step, and SenseFlow-SD3.5-Medium~\cite{senseflow} uses four. They cover DiT~\cite{dit}, UNet, and MMDiT~\cite{sd3} architectures. We use OrbitQuant~\cite{orbitquant} with GPTQ~\cite{gptq} at W2A4 and W2A3 for the main comparison. Additional comparisons use SVDQuant~\cite{svdquant} at W4A4 and W3A4, retaining its high-precision low-rank branch during recovery. WxAy denotes $x$-bit weights and $y$-bit activations. PixArt generates $512\times512$ images and SD3.5 generates $1024\times1024$ images. The sampling schedule is unchanged after recovery. Appendix~\ref{sec:reproduction} details the quantized representations.

\paragraph{Recovery and baselines.}
For each model, methods share PTQ weights, COCO train2017 captions, and 2000 generator updates. Using full-precision generator outputs as reference, EfficientDM~\cite{efficientdm} learns low-rank adapters, QuEST~\cite{quest} selectively tunes layers, and QVGen~\cite{qvgen} trains auxiliary branches removed after recovery. The target score comes from the original distillation teacher, with generator-only supervision evaluated in Section~\ref{sec:teacherfree}. Recovery uses no real training images. DM uses two online-score updates per generator update. Experiments run on NVIDIA RTX PRO 6000 Blackwell GPUs. Appendix~\ref{sec:baselineimplementation} details the implementations.

\paragraph{Evaluation.}
We report FID~\cite{fid}, CLIP~\cite{clip}, ImageReward~\cite{imagereward}, and GenEval~\cite{geneval}. COCO-2k~\cite{coco} uses 2000 held-out val2017 captions for within-domain evaluation. These validation captions are separate from the recovery pool. GenEval and MJHQ-5K provide zero-shot, cross-domain evaluation after COCO-only recovery. MJHQ-5K uses 5000 prompts from MJHQ-30K~\cite{playground}. Methods share prompts, noises, MJHQ reference images, and original sampling steps. After VAE decoding, FID uses Clean-FID~\cite{cleanfid} and CLIP uses ViT-L/14. GenEval tests object presence, attributes, counts, and spatial relations. ImageReward complements distributional FID with preference-related judgments. Together, these metrics evaluate image realism, prompt alignment, and composition. Appendix~\ref{sec:datasetdetails} gives the full protocol.

\FloatBarrier
\makeatletter
\renewcommand\paragraph{\@startsection{paragraph}{4}{\z@}{5pt plus .5pt minus .5pt}{-1em}{\normalfont\normalsize\bfseries}}
\makeatother

\setcounter{topnumber}{2}
\setlength{\dbltextfloatsep}{8pt plus 1pt minus 1pt}
\setlength{\floatsep}{8pt}
\begin{table*}[!t]
\centering
\caption{Recovery from SVDQuant~\cite{svdquant} at W4A4 and W3A4 on COCO-2k. Bold marks the best result per model and precision.}
\label{tab:svdrecovery}
\tableformat
\begin{tabularx}{\linewidth}{@{}llYYY@{}}
\toprule\rowcolor{TableHeader}
\textbf{Bits} & \textbf{Method} & \textbf{FID}$\downarrow$ & \textbf{CLIP}$\uparrow$ & \textbf{IR}$\uparrow$\\\midrule
\rowcolor{TableHeader}
\multicolumn{5}{@{}l}{\textbf{PixArt-OneStep}}\\
W4A4 & SVDQuant & 51.15 & 25.36 & 0.680\\
\rowcolor{TableOurs}
 & SVDQuant + DMQuant & \textbf{49.59} & \textbf{25.67} & \textbf{0.717}\\
\midrule
W3A4 & SVDQuant & 53.93 & 24.96 & 0.567\\
\rowcolor{TableOurs}
 & SVDQuant + DMQuant & \textbf{50.21} & \textbf{25.52} & \textbf{0.652}\\
\midrule
\rowcolor{TableHeader}
\multicolumn{5}{@{}l}{\textbf{SenseFlow-SD3.5-Medium}}\\
W4A4 & SVDQuant & \textbf{41.97} & \textbf{25.94} & 0.670\\
\rowcolor{TableOurs}
 & SVDQuant + DMQuant & 42.84 & 25.85 & \textbf{1.019}\\
\midrule
W3A4 & SVDQuant & 50.59 & 25.71 & 0.430\\
\rowcolor{TableOurs}
 & SVDQuant + DMQuant & \textbf{43.19} & \textbf{25.95} & \textbf{0.940}\\
\bottomrule
\end{tabularx}

\end{table*}

\begin{figure}[t]
\captionsetup{hypcap=false}
\centering
\includegraphics[width=\linewidth]{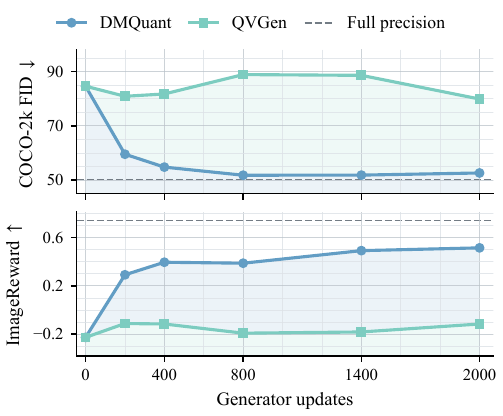}
\caption{Training progress on PixArt-OneStep with OrbitQuant W2A4, following one recovery run per method from the same PTQ initialization. Dashed lines mark full-precision quality.}
\label{fig:trainingcurve}

\end{figure}

\subsection{Recovering Low-Bit Generation}
\noindent\textbf{\dmq{} Performs Consistently Better on One-Step Generators.}
\dmq{} gives the best quantized COCO FID, CLIP, and ImageReward on both one-step generators at W2A4 and W2A3, as shown in Table~\ref{tab:pixart}. GenEval also improves over PTQ in all four configurations, while recovery retains their single sampling step.

\noindent\textbf{\dmq{} Recovers Four-Step Generation at Both Precisions.}
On SD3.5, DM improves all metrics over PTQ at both precisions, with the highest ImageReward and lowest W2A4 COCO FID. QVGen and QuEST achieve lower W2A3 FID. DMQuant and the strongest baseline have similar W2A4 FID on four-step SD3.5. Both one-step generators show substantially larger recovery gains at both precisions.

\paragraph{Generalization from COCO to MJHQ.}
Table~\ref{tab:pixart} evaluates COCO-trained generators on MJHQ-5K with fixed parameters, quantization, and sampling steps. The change in prompt styles and reference images tests cross-domain recovery. DM improves FID, CLIP, and ImageReward over PTQ at both precisions of PixArt and SDXL, showing that recovery transfers beyond COCO captions.

\paragraph{Recovery across PTQ methods.}
Table~\ref{tab:svdrecovery} extends recovery to SVDQuant at W3A4 and W4A4. DM improves all three metrics at W3A4 on both generators and at W4A4 on PixArt. On SD3.5 W4A4, ImageReward increases while FID and CLIP remain close to PTQ. Recovery gains extend across both rotated-codebook and low-rank residual quantization representations.

\begin{figure}[t]
\centering
\captionsetup{skip=3pt}
\includegraphics[width=\linewidth]{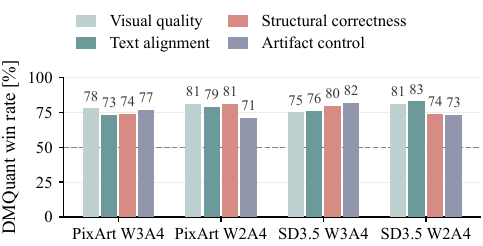}
\caption{Human preference for \dmq{} over QVGen across four criteria, evaluated by 20 independent raters. Values are win rates in percent. The dashed line marks equal preference.}
\label{fig:human}
\end{figure}

\paragraph{Quantization strength.}
Reducing PixArt activation precision from four to three bits sharply worsens PTQ quality. QuEST and QVGen improve this starting point, while DM achieves stronger recovery. SDXL retains similar recovered quality at both activation precisions. Figure~\ref{fig:qualrecovery} shows recovered object structures and coherent scenes.

\paragraph{Recovery progress and training cost.}
Figure~\ref{fig:trainingcurve} tracks recovery from the same PTQ initialization. DM reaches FID 59.57 after 200 updates and stays near 52 from 800 updates onward. EfficientDM remains near FID 85, while QVGen fluctuates at substantially higher FID through 2000 updates. ImageReward also increases substantially, indicating that the FID improvement accompanies better preference-related quality. The early separation between methods persists at the common update budget. These trajectories show that the final quality gap is established during the initial recovery updates.

\noindent \textbf{Human evaluation.}
We compare \dmq{} with QVGen on 200 prompts comprising 80 COCO~\cite{coco}, 80 MJHQ~\cite{playground}, and 40 PartiPrompts~\cite{parti}, using matched prompts and input noise with randomized left/right order. Twenty independent raters assess visual quality, text alignment, structural correctness, and artifact control, with five raters per image pair and ties resolved through revoting. Prompt-level majority votes favor DMQuant in 71--83\% of cases across all four criteria, as shown in Figure~\ref{fig:human}.

\setcounter{topnumber}{2}
\suppressfloats[t]

\begin{table}[t]
\centering
\captionsetup{skip=3pt}
\caption{Training cost for 2000 generator updates on PixArt-OneStep with OrbitQuant W2A4. DMQuant costs include both online-score updates per generator update.}
\label{tab:trainingcost}
\tableformat
\setlength{\tabcolsep}{1.5pt}
\begin{tabularx}{\linewidth}{@{}lYYY@{}}
\toprule\rowcolor{TableHeader}
\textbf{Method} & \shortstack{\textbf{Time/update}\\\textbf{[s]}} & \shortstack{\textbf{Total time}\\\textbf{[h]}} & \shortstack{\textbf{Peak memory}\\\textbf{[GB]}} \\\midrule
EfficientDM & 1.31 & 0.76 & 6.4\\
QuEST & 1.30 & 0.74 & 14.8\\
QVGen & 1.38 & 0.81 & 13.1\\
\rowcolor{TableOurs}
DMQuant & 2.38 & 1.33 & 23.0\\
\bottomrule
\end{tabularx}

\end{table}

\newlength{\dmqSavedTextFloatSep}
\newlength{\dmqSavedFloatSep}
\setlength{\dmqSavedTextFloatSep}{\textfloatsep}
\setlength{\dmqSavedFloatSep}{\floatsep}
\setlength{\textfloatsep}{8pt plus 1pt minus 1pt}
\setlength{\floatsep}{8pt plus 1pt minus 1pt}

\begin{table}[t]
\centering
\captionsetup{skip=3pt}
\caption{Effect of the Regression weight on DM recovery with PixArt-OneStep and OrbitQuant W3A4.}
\label{tab:hybrid}
\tableformat
\begin{tabularx}{\linewidth}{@{}lYYY@{}}
\toprule
\rowcolor{TableHeader}
$\boldsymbol{\lambda}$ & \textbf{FID}$\downarrow$ & \textbf{CLIP}$\uparrow$ & \textbf{IR}$\uparrow$ \\
\midrule
\rowcolor{TableOurs}
0 (\dmq) & 49.97 & 25.59 & 0.704 \\
0.03 & 50.94 & 25.51 & 0.637 \\
0.3 & 52.07 & 25.32 & 0.557 \\
3 & 61.29 & 25.27 & 0.307 \\
\rowcolor{TableRegression}
Regression & 62.95 & 25.26 & 0.251 \\
PTQ & 50.77 & 25.39 & 0.631 \\
\bottomrule
\end{tabularx}

\end{table}

\begin{table}[t]
\centering
\captionsetup{skip=3pt}
\caption{Recovery with and without the original multi-step teacher on PixArt-OneStep with OrbitQuant W2A4. The teacher-free version learns from samples produced by the full-precision one-step generator.}
\label{tab:sampletarget}
\tableformat
\setlength{\tabcolsep}{2pt}
\begin{tabularx}{\linewidth}{@{}lYYY@{}}
\toprule\rowcolor{TableHeader}
\textbf{Method} & \textbf{FID}$\downarrow$ & \textbf{CLIP}$\uparrow$ & \textbf{IR}$\uparrow$\\\midrule
PTQ only & 84.64 & 22.75 & -0.229\\
DMQuant with teacher & \textbf{52.28} & 25.01 & \textbf{0.507}\\
DMQuant without teacher & 52.39 & \textbf{25.06} & 0.467\\
\bottomrule\end{tabularx}

\end{table}

\subsection{Ablation Study}
\label{sec:ablations}
We compare recovery objectives through Regression and DM, vary the Regression weight, and evaluate DM without the original teacher. We keep the quantized representation fixed in these comparisons. The comparisons isolate supervision changes within each quantized generator. The generator update budget is unchanged across loss weights.

\begin{samepage}
\noindent\textbf{Training cost.} DM's extra score updates increase per-update cost, as shown in Table~\ref{tab:trainingcost}. Each recovery iteration trains the online denoiser and evaluates the frozen target, in addition to updating the generator. This raises both recovery time and peak training memory. Peak training memory accounts for score-network parameters and optimizer state alongside the quantized generator. Yet 200 updates, about eight minutes at the measured rate, outperform all three baselines at 2000 updates in FID and ImageReward. The trajectory shows a quality advantage early in recovery despite the higher per-update expense. The score networks are discarded for inference, so their cost adds neither sampling steps nor auxiliary branches to the deployed generator.
\par
\end{samepage}

\subsubsection{Regression and DM}
Regression minimizes $\mathcal{L}_{\mathrm{reg}}$ between quantized and full-precision outputs from the same prompt and noise. \dmq{} improves generated quality while allowing a larger MSE. Figure~\ref{fig:energy} shows that Regression suppresses middle-band energy, while \dmq{} retains energy near the full-precision distribution. The supplementary comparison with Regression (LPIPS) also favors \dmq{} in the two tested settings reported in Table~\ref{tab:objectives}. LPIPS improves on MSE Regression, indicating that the metric used to compare outputs also affects recovery. The two loss variants constrain individual outputs, while DM uses score estimates to supervise the generated distribution.

\subsubsection{Recovery without the Original Teacher}
\label{sec:teacherfree}
The original distillation teacher may be absent when a pretrained generator is released. We evaluate recovery using only the released full-precision generator, which supplies the samples defining the target distribution and the network used to learn its denoising behavior.

We generate samples from the full-precision model, add random noise, and train a copy of that model to remove the noise. Varying the noise level turns the generator outputs into denoising examples for the fitted supervision network.


Once fitted, this network is frozen and supplies the supervision used during DM recovery. Neither fitting this network nor recovering the quantized generator loads the original teacher's weights or uses real training images. A separate online denoiser continues to track the quantized generator as its outputs change during recovery.

Table~\ref{tab:sampletarget} evaluates this setting on PixArt-OneStep. Without the original teacher, DMQuant reaches FID 52.39, close to 52.28 with teacher guidance. Held-out denoising measurements show that the trained copy models the generator's samples, as reported in Table~\ref{tab:fitdenoising}. The supervision networks are used only during training. The recovered generator retains its architecture, precision, and sampling steps at inference. Appendix~\ref{sec:fittedtargets} gives the fitting details and additional controls.

\subsubsection{Regression Weight}
We add Regression to DM through $\mathcal{L}_{\lambda}=\mathcal{L}_{\mathrm{DM}}+\lambda\mathcal{L}_{\mathrm{reg}}$. Table~\ref{tab:hybrid} varies this weight with the same OrbitQuant W3A4 representation. Increasing its weight worsens FID, CLIP, and ImageReward, while DM remains active at intermediate weights. Even the smallest Regression weight reduces ImageReward. Enforcing closer agreement with reference outputs can therefore oppose distributional recovery, supporting DM without an additional MSE term in this setting.

\let\paragraph\dmqSavedParagraph

\section{Conclusion}
We introduced \dmq{} for recovering low-bit diffusion generators through distribution matching. Experiments show particularly strong gains on one-step models. COCO-only recovery also achieves strong results on MJHQ-5K and GenEval, showing transfer beyond the recovery prompts. Learning supervision from full-precision generator samples enables recovery without the original teacher. The supervision networks are used only during training, preserving the deployed generator's architecture, precision, and sampling budget. Human preference supports improvements in visual quality, text alignment, structure, and artifact control. Together, these findings support distributional fidelity as an objective for recovering compressed generative models.

\clearpage
\setlength{\textfloatsep}{\dmqSavedTextFloatSep}
\setlength{\floatsep}{\dmqSavedFloatSep}
\section*{LLM Usage Statement}
OpenAI Codex was used to support manuscript preparation. Specifically, the tool assisted in refining academic English expression, performing grammar and typography checks, and organizing reference literature. The tool was not involved in data collection, theoretical modeling, statistical calculations, or the interpretation of findings. The authors retain full responsibility for the scientific content, methodology, and conclusions presented in this work.

{\small\bibliographystyle{ieeenat_fullname}\bibliography{main}}
\clearpage
\appendix
\maketitlesupplementary
\setcounter{totalnumber}{6}
\setcounter{topnumber}{3}
\renewcommand{\textfraction}{.05}
\renewcommand{\floatpagefraction}{.85}
\renewcommand{\dblfloatpagefraction}{.85}
\captionsetup[table]{skip=3pt}
\makeatletter
\setlength{\@fpsep}{12pt}
\setlength{\@dblfpsep}{12pt}
\setlength{\@fpbot}{0pt plus 1fil}
\setlength{\@dblfpbot}{0pt plus 1fil}
\makeatother
\section{Experimental Details}
\subsection{Datasets and Evaluation}
\label{sec:datasetdetails}
\paragraph{Training and calibration.}
All recovery prompts come from COCO train2017 captions~\cite{coco}. We use a shared shuffled caption order to construct model-specific pools: 40,000 captions for PixArt-OneStep, 10,000 for SDXL-OneStep, and 4,000 for SenseFlow-SD3.5-Medium. Within each model, DMQuant, EfficientDM, QuEST, and QVGen use the same pool. All four methods train with text prompts and latent noise, without real training images. Text embeddings are precomputed. PTQ calibration collects full-precision activations from 128 training prompts across the original sampling steps.

\paragraph{Image quality and text alignment.}
COCO-2k uses the first 2,000 captions from COCO val2017, held out from the train2017 recovery captions. It evaluates generalization to new prompts within the COCO domain. We fix the input noise for each prompt across methods and fix intermediate re-noising variables for few-step sampling. We compute FID with Clean-FID, image--text alignment with CLIP ViT-L/14, and ImageReward. PixArt-OneStep generates $512\times512$ images and SenseFlow-SD3.5-Medium generates $1024\times1024$ images. SDXL-OneStep uses the released model of Yin et al.~\cite{dmd2} with a UNet backbone from SDXL~\cite{sdxl}. PixArt-OneStep uses the PixArt architecture~\cite{pixartalpha} in latent space~\cite{ldm}.

\paragraph{Cross-dataset evaluation.}
MJHQ-5K evaluates 5000 prompts from MJHQ-30K~\cite{playground}. Its Midjourney-style descriptions differ from COCO captions. Neither MJHQ nor GenEval prompts are used for recovery, giving zero-shot, cross-domain evaluations. All methods use the same MJHQ subset and reference images for Clean-FID. Recovered parameters remain fixed for cross-dataset evaluation. Metrics are measured on images after VAE decoding.

\paragraph{Compositional generation.}
GenEval~\cite{geneval} uses 553 prompts with four generated images per prompt, giving 2,212 images per evaluated model. Its object, counting, color, and spatial-relation evaluations complement the image-quality and text-alignment metrics.

\subsection{Quantization and Recovery}
\label{sec:reproduction}
\paragraph{Quantization baselines.}
We implement SVDQuant~\cite{svdquant} and OrbitQuant~\cite{orbitquant} within a common recovery framework. SVDQuant uses smoothing and a rank-32 high-precision branch, followed by quantization of the residual weights. OrbitQuant applies a fixed input rotation, rowwise weight normalization, tokenwise activation normalization, and a nonuniform Gaussian codebook. GPTQ uses calibration statistics to round the SVDQuant residual or select OrbitQuant weight codewords. Recovery retains each baseline's quantization representation. Quantization is simulated by quantize-and-dequantize operations with straight-through gradients.

\paragraph{Quantized layers and precision.}
Attention and feed-forward projections use dynamic activation quantization. Embeddings, modulation, output heads, convolutions, and attention-internal products retain high precision. Auxiliary recovery branches are merged or removed before inference. Appendix~\ref{sec:hyperparameters} gives the optimization settings.

\paragraph{Regression for few-step generators.}
Regression samples a step, runs preceding quantized steps without gradients, and differentiates through the selected clean-latent prediction. The full-precision target uses the same step input. The published recovery baselines sample states along the full-precision generator's trajectory, following their training protocols.

\subsection{Recovery Baselines}
\label{sec:baselineimplementation}
We adapt EfficientDM~\cite{efficientdm}, QuEST~\cite{quest}, and QVGen~\cite{qvgen} to the shared OrbitQuant/GPTQ model. One-step training matches the full-precision distilled student's outputs on Gaussian noise and prompts. Four-step training samples states uniformly along the full-precision student's rollout. All methods share the caption set and update budget.

\paragraph{EfficientDM.}
Rank-32 QALoRA updates precede weight re-quantization, with quantized base weights frozen and weight scales trainable. Adapters are merged before evaluation.

\paragraph{QuEST.}
Time-conditioning layers remain in full precision, so we skip their quantization-recovery stage and use the full update budget to fine-tune feed-forward layers. The loss combines the mean MSE at selected-layer outputs with MSE at the final generator output.

\paragraph{QVGen.}
We train the full generator with rank-32 auxiliary branches initialized from the weight quantization residual. Their ranks decay through $32,16,8,4,2,1,0$, and the branches are removed after training.

\paragraph{Dynamic quantization and initialization.}
Static activation step-size learning in EfficientDM and QuEST is omitted under dynamic quantization. QVGen clipping is inactive for OrbitQuant's L2-normalized codebook. We use on-grid latent weights for the one-step models.

\section{Analysis of Recovery Objectives}
\subsection{Band-Energy Derivation}
\label{sec:bandderivation}
Let $\mathcal{F}=\sigma(T,c)$ and $m=\E[X\mid\mathcal{F}]$. The conditional mean minimizes squared prediction error. Linearity gives $P_km=\E[P_kX\mid\mathcal{F}]$, so
\begin{equation}
 \E\langle P_km,P_k(X-m)\rangle=0.
\end{equation}
Expanding the second moment yields
\begin{align}
 \E\|P_kX\|^2
 &=\E\|P_km\|^2+\E\|P_k(X-m)\|^2.
\end{align}
Rearranging gives Eq.~\eqref{eq:energy}. The unresolved energy is also the expected trace of the conditional covariance of $P_kX$.

For the Wiener approximation, the estimated coordinate is $g_j=a_jT_j$ with $a_j=s_j/(s_j+v_j)$. Its second moment is $s_j^2/(s_j+v_j)$. Summing over coordinates gives Eq.~\eqref{eq:band}. The empirical diagnostic uses full-precision energy for the signal and PTQ residual energy for the perturbation. The measured output energy also reflects the interaction between the signal and residual. Writing $Y=X+e$ gives
\begin{equation}
 \E\|P_kY\|^2
 =S_k+\E\|P_ke\|^2+2\E\langle P_kX,P_ke\rangle.
\end{equation}
This decomposition explains how correlated residuals can either add or remove spectral energy. In pixel space, the VAE decoder further transforms the latent frequency content. Latent measurements therefore connect the recovery objective directly to the representation being optimized.

\begin{table*}[!t]
\centering
\caption{Global optima of the four-dimensional quantized generator. Values average 32 orthogonal rotations. The reference energy is 16. The distribution-preserving construction attains zero distribution distance at every listed bitwidth.}
\label{tab:oracle}
\tableformat
\begin{tabularx}{\linewidth}{@{}lYYYY@{}}
\toprule
\rowcolor{TableHeader}
\textbf{Weight bits} & \multicolumn{3}{c}{\textbf{Global Regression optimum}} & \textbf{Distribution solution} \\
\cmidrule(lr){2-4}
 & $D_b^*/16\downarrow$ & Energy ratio & $W_2^2\downarrow$ & $W_2^2\downarrow$ \\
\midrule
1 & 0.258487 & 0.741513 & 1.927495 & \cellcolor{TableOurs}\textbf{0} \\
2 & 0.047334 & 0.952666 & 0.336000 & \cellcolor{TableOurs}\textbf{0} \\
3 & 0.008524 & 0.991476 & 0.060400 & \cellcolor{TableOurs}\textbf{0} \\
4 & 0.001473 & 0.998527 & 0.013176 & \cellcolor{TableOurs}\textbf{0} \\
\bottomrule
\end{tabularx}
\end{table*}

\begin{table*}[!t]
\centering
\caption{Recovery-objective ablation on PixArt-OneStep. Each configuration shares its PTQ starting point and 2000-update budget. Regression uses MSE between outputs from the same prompt and noise. Its LPIPS variant measures the loss on decoded images. Bold marks the best result per column.}
\label{tab:objectives}
\tableformat
\begin{tabularx}{\linewidth}{@{}lYYYYYY@{}}
\toprule\rowcolor{TableHeader}
\textbf{Objective} & \multicolumn{3}{c}{\textbf{SVDQuant W3A4}} & \multicolumn{3}{c}{\textbf{OrbitQuant W2A4}}\\\cmidrule(lr){2-4}\cmidrule(lr){5-7} & \textbf{FID}$\downarrow$ & \textbf{CLIP}$\uparrow$ & \textbf{IR}$\uparrow$ & \textbf{FID}$\downarrow$ & \textbf{CLIP}$\uparrow$ & \textbf{IR}$\uparrow$\\\midrule
PTQ & \mbox{53.93} & \mbox{24.96} & \mbox{0.567} & \mbox{85.13} & \mbox{22.75} & \mbox{-0.229}\\
\rowcolor{TableRegression}
Regression & \mbox{77.76} & \mbox{24.83} & \mbox{-0.011} & \mbox{97.79} & \mbox{23.97} & \mbox{-0.339}\\
Regression (LPIPS) & 52.36 & 25.37 & 0.617 & 54.38 & 24.95 & 0.427\\
\rowcolor{TableOurs}
\dmq & \mbox{\textbf{50.21}} & \mbox{\textbf{25.52}} & \mbox{\textbf{0.652}} & \mbox{\textbf{52.28}} & \mbox{\textbf{25.01}} & \mbox{\textbf{0.507}}\\
\bottomrule\end{tabularx}

\end{table*}


\subsection{An Exactly Solved Generator}
\label{sec:oracle}
We construct a low-bit generator whose target distribution is exactly realizable and compute its global Regression optimum. The optimum contracts output energy despite the availability of a distribution-preserving generator at the same precision.

\paragraph{Generator and quantization.}
For $Z\sim\mathcal{N}(0,I_4)$, let $S(Z)=AZ$, where $A=HR$, $R$ is orthogonal, and
\begin{equation}
 H=H_2\otimes H_2,\qquad
 H_2=\begin{bmatrix}1&1\\1&-1\end{bmatrix}.
\end{equation}
Since $HH^\top=4I$, the reference distribution is $\mathcal{N}(0,4I)$ for every rotation. The quantized generator is $G_B(Z)=BZ$. Its rows satisfy $b_i=s_iq_i$, with continuous scales $s_i\geq0$ and code vectors $q_i\in\mathcal{C}_b^4$, where
\begin{equation}
 \mathcal{C}_b=\{-(2^b-1),-(2^b-3),\ldots,2^b-1\}.
\end{equation}
The codebook has $2^b$ uniformly spaced values. Activations remain continuous, isolating weight quantization.

\paragraph{Global Regression optimum.}
The population objective separates across output rows,
\begin{equation}
 D_b^*=\min_{B}\E\|(A-B)Z\|^2
      =\min_B\|A-B\|_F^2.
\end{equation}
For a candidate $q$, the optimal row scale is
\begin{equation}
 s_i^*(q)=\frac{\langle a_i,q\rangle_+}{\|q\|^2},
 \qquad u_+=\max(u,0).
\end{equation}
Enumerating $\mathcal{C}_b^4$ and optimizing each scale gives the global minimum.

Each optimal row satisfies $\langle a_i-b_i,b_i\rangle=0$. Summing over rows yields
\begin{equation}
 \E\|G_{B_{\rm reg}}(Z)\|^2
 =\E\|S(Z)\|^2-D_b^*.
 \label{eq:oracleenergy}
\end{equation}
The remaining Regression error removes output energy at the global regression optimum. A positive $D_b^*$ therefore gives a different output distribution.

\paragraph{Exact distribution recovery.}
The matrix $B=H$ is feasible at every bitwidth because its entries are $\pm1$. Gaussian rotation invariance gives
\begin{equation}
 HZ\overset{d}{=}HRZ,\qquad
 W_2^2(p_{HZ},p_{HRZ})=0.
\end{equation}
This generator preserves the target distribution by changing the output associated with each seed.

\paragraph{An explicit two-bit example.}
Choose $R=\operatorname{diag}(U,U)$ with
\begin{equation}
 U=\frac15\begin{bmatrix}3&-4\\4&3\end{bmatrix}.
\end{equation}
Each reference row has two entries of magnitude $7/5$ and two of magnitude $1/5$. Matching their signs and comparing the available code magnitudes gives optimal scale $11/25$, with magnitude 3 on the larger entries and magnitude 1 on the smaller entries. Each row has minimum error $16/125$, giving
\begin{equation}
 D_2^*=\frac{64}{125},\qquad
 B_{\rm reg}B_{\rm reg}^\top=\frac{484}{125}I.
\end{equation}
Its energy ratio is $121/125$, and its squared Wasserstein distance is $4(2-\sqrt{484/125})^2\simeq0.004163$. The feasible generator $HZ$ has zero distribution distance. For the same target distribution with $R=I$, Regression also attains zero error. This comparison isolates the extra representation burden of the seed correspondence.

\paragraph{Numerical evaluation.}
Table~\ref{tab:oracle} averages population quantities over 32 QR-generated orthogonal rotations. Gaussian $W_2^2$ is computed from the output covariance eigenvalues. All tested Regression optima have positive error and distribution distance, while $B=H$ preserves the target distribution exactly.

\subsection{Empirical Objective Comparisons}
Table~\ref{tab:objectives} compares MSE and LPIPS variants of Regression with DM on PixArt-OneStep. LPIPS substantially improves on MSE, while DM gives the best FID, CLIP, and ImageReward in both configurations. Each configuration uses a shared PTQ representation and learning rate $10^{-5}$. The SD3.5 Regression control and SVDQuant W4A4 recovery use $10^{-6}$.

\paragraph{Few-step recovery and collapsed initialization.}
On four-step SD3.5 at OrbitQuant W2A4, MSE Regression reaches FID 50.12, CLIP 25.99, and ImageReward 0.534. DM gives lower FID and higher ImageReward, while Regression gives higher CLIP. SVDQuant W2A4 produces collapsed outputs on PixArt-OneStep and SD3.5, and DM does not restore usable generation in these settings.
\label{sec:failurecases}

\paragraph{Noise-to-image correspondence.}
We compare fixed shared-noise and Hungarian-matched latent MSE using 32 prompts and 64 seeds per prompt. Matching operates within each prompt. Across PixArt W2A4, W3A4, and W4A4, the cost reduction is at most 0.001 at the reported precision. The tested SD3.5 configurations have equal fixed and matched costs. Independent full-precision seed sets have no shared-noise correspondence and give a lower cost after assignment.

\paragraph{Recovery dynamics.}
DM improves PixArt FID within 100 updates at W2A4 and W3A4, sustaining recovery through 2000 updates. Regression worsens W3A4 by the first evaluation and progressively worsens W2A4 after 250 updates. At W2A4, validation MSE falls from 0.386 to 0.290 while FID rises from 85.13 to 98.97. In discrete diffusion, RACC~\cite{racc2026} also emphasizes feedback across iterations, using confidence trajectories to calibrate decoding decisions.

\section{Recovery Extensions and Deployment}

\begin{figure}[!t]
\centering
\includegraphics[width=\linewidth]{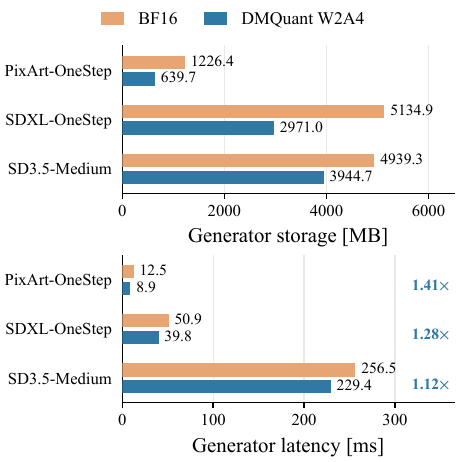}
\caption{Generator storage and generator-only latency on NVIDIA RTX PRO 6000 Blackwell at batch size 1. Blue annotations report speedup over BF16.}
\label{tab:deployment}
\end{figure}

\begin{table*}[!t]
\centering
\caption{Recovery hyperparameters for PixArt-OneStep, SDXL-OneStep, and SD3.5-Medium.}
\label{tab:hyperparameters}
\tableformat
\setlength{\tabcolsep}{3pt}
\renewcommand{\tabularxcolumn}[1]{m{#1}}
\begin{tabularx}{\linewidth}{@{}llYYYY@{}}
\toprule\rowcolor{TableHeader}
\textbf{Method} & \textbf{Optimizer} & \textbf{Schedule} & \textbf{PixArt LR} & \textbf{SDXL LR} & \textbf{SD3.5 LR}\\
\midrule
EfficientDM & AdamW & Linear & $[1.8,3.6]\times10^{-6}$ & $[1.7,4.8]\times10^{-6}$ & $[5.1,10]\times10^{-5}$\\
\midrule
QuEST & Adam & Constant & $10^{-5}$ & $10^{-6}$ & $10^{-5}$\\
\midrule
QVGen & AdamW & Cosine & $10^{-5}$ & $10^{-6}/3\times10^{-6}$ & $3\times10^{-5}$\\
\midrule
DMQuant & Adam & Constant & $10^{-5}$ & $10^{-6}$ & $10^{-6}$\\
\bottomrule
\end{tabularx}

\end{table*}

\begin{table}[!t]
\centering
\caption{Held-out PixArt denoising error on 256 prompts. The last two columns are targets fitted for 4k updates from teacher or student initialization.}
\label{tab:fitdenoising}\tableformat
\begin{tabularx}{\linewidth}{@{}lYYYY@{}}
\toprule\rowcolor{TableHeader}
$t$ & Teacher & Student & Teacher init. & Student init.\\\midrule
50 & 0.562 & 0.646 & 0.526 & 0.527\\
100 & 0.369 & 0.484 & 0.345 & 0.346\\
200 & 0.193 & 0.344 & 0.182 & 0.182\\
400 & 0.0543 & 0.1728 & 0.0515 & 0.0516\\
600 & 0.0107 & 0.0957 & 0.01 & 0.01\\
800 & 0.00112 & 0.01419 & 0.00099 & 0.00099\\
\bottomrule\end{tabularx}

\end{table}


\begin{table}[t]
\centering
\caption{Teacher-initialized target fitting with OrbitQuant.}
\label{tab:targetextensions}
\tableformat
\begin{tabularx}{\linewidth}{@{}lYYY@{}}
\toprule\rowcolor{TableHeader}
\textbf{Configuration} & \textbf{FID}$\downarrow$ & \textbf{CLIP}$\uparrow$ & \textbf{IR}$\uparrow$\\\midrule
PixArt W3A4, fit 4k &49.69&25.59&0.665\\
SD3.5 W3A4, fit 4k &43.44&25.60&0.652\\
SD3.5 W3A4, fit 16k &46.87&25.69&0.503\\\bottomrule
\end{tabularx}

\end{table}

\begin{figure}[t]
\centering
\includegraphics[width=\linewidth]{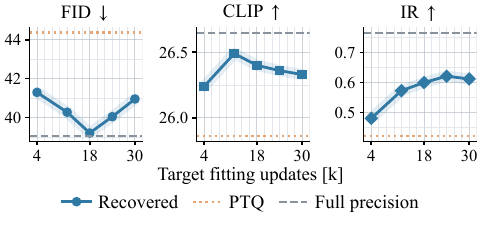}
\caption{Recovery quality after fitting the teacher-initialized target on SDXL-Turbo W2A4 for different durations.}
\label{tab:targetfit}
\end{figure}

\subsection{Deployment Measurements}
\label{sec:deployment}
Figure~\ref{tab:deployment} uses W2A4 with INT8-expanded weights. Timings exclude text encoding and VAE decoding and average three rounds of 100 requests; BF16 averages runs before and after quantized benchmarking. INT8 tensor-core products use INT32 accumulation and a scale epilogue. Resolutions and steps are unchanged. Storage includes persistent buffers; SD3.5 positional encodings use 906\,MB in float32 after quantization, versus bfloat16. Hybrid Token Compression~\cite{hybridtoken2026} reduces visual-token budgets, while Video Encoders Built on Image Representations~\cite{videoencoders2026} allocates them across frames. Both offer complementary representation compression.

\subsection{Target Scores from Generated Samples}
\label{sec:fittedtargets}
Without the original teacher, we fit a denoiser initialized from the full-precision generator to its samples, using 4k updates and guidance 1. Neither fitting nor recovery loads teacher weights, as evaluated in Table~\ref{tab:sampletarget}. Access to expert supervision is also a resource constraint in Markets of Minds~\cite{marketsofminds2026}, which studies assistance under shared expert-capacity limits.

\paragraph{Teacher-initialized targets.}
Teacher-initialized recovery on PixArt W2A4 gives FID 52.48, CLIP 24.98, and ImageReward 0.455. Figure~\ref{tab:targetfit} varies fitting on SDXL-Turbo~\cite{add}: FID is lowest at 18k updates and ImageReward highest at 24k. Fitting uses batch size 8 and learning rate $10^{-5}$, followed by recovery at $10^{-6}$. Teacher guidance is 4.5 on PixArt and 4 on SD3.5.

\begin{samepage}
Table~\ref{tab:targetextensions} extends fitting to PixArt and SD3.5 W3A4. Longer SD3.5 fitting worsens FID and ImageReward. Teacher and generator initialization reach similar held-out denoising errors in Table~\ref{tab:fitdenoising}.
\par
\end{samepage}

\subsection{Recovery of FLUX.1-schnell}
\label{sec:flux}
Table~\ref{tab:fluxquality} extends recovery to the 12B-parameter FLUX.1-schnell~\cite{fluxschnell}, using four steps at $1024\times1024$ and FLUX.1-dev~\cite{fluxdev} as the target score. DMQuant recovers half of the FID gap and 93\% of the ImageReward gap between W2A4 PTQ and BF16, while retaining CLIP alignment.

\begin{table}[!t]
\centering
\caption{Four-step FLUX.1-schnell recovery on COCO-2k. Bold compares the two W2A4 configurations.}
\label{tab:fluxquality}
\tableformat
\begin{tabularx}{\linewidth}{@{}lYYY@{}}
\toprule\rowcolor{TableHeader}
\textbf{Configuration} & \textbf{FID}$\downarrow$ & \textbf{CLIP}$\uparrow$ & \textbf{IR}$\uparrow$\\
\midrule
\rowcolor{TableReference} BF16 & 37.22 & 26.57 & 0.990\\
W2A4 PTQ & 42.50 & 26.44 & 0.785\\
\rowcolor{TableOurs} W2A4 + DMQuant & \textbf{39.86} & \textbf{26.45} & \textbf{0.976}\\
\bottomrule
\end{tabularx}
\end{table}

\paragraph{Recovery settings.}
Recovery uses 4,000 COCO train2017 captions and uniform W2A4 codebooks with OrbitQuant. Sharded AdamW updates the generator at $10^{-6}$ with batch size 8. Rank-64 online-score LoRA adapters train at $10^{-5}$, twice per generator step. Independent validation on 1,000 held-out train2017 captions selects the 250-update model by FID to teacher-generated samples, within a 2000-update budget. Evaluation prompts remain held out.

\section{Hyperparameters}
\label{sec:hyperparameters}
Table~\ref{tab:hyperparameters} uses 2000 updates, batch sizes 8/4/4 for PixArt/SDXL/SD3.5, BF16 mixed precision, and gradient checkpointing. EfficientDM uses layer-dependent rates, row-norm learning at $10^{-6}$, and weight decay $10^{-2}$. QVGen uses weight decay $10^{-4}$, 10\% warmup, and AdamW with $\beta=(0.9,0.95)$. Its SDXL rates are listed as W2A4/W2A3. QVGen and both DMQuant networks clip gradient norms to 1. DMQuant uses equal generator and online-score rates.

\clearpage
\onecolumn
\section{Case Study}
\label{sec:morequalitative}
\begin{figure}[!h]
\centering
\includegraphics[width=.88\linewidth]{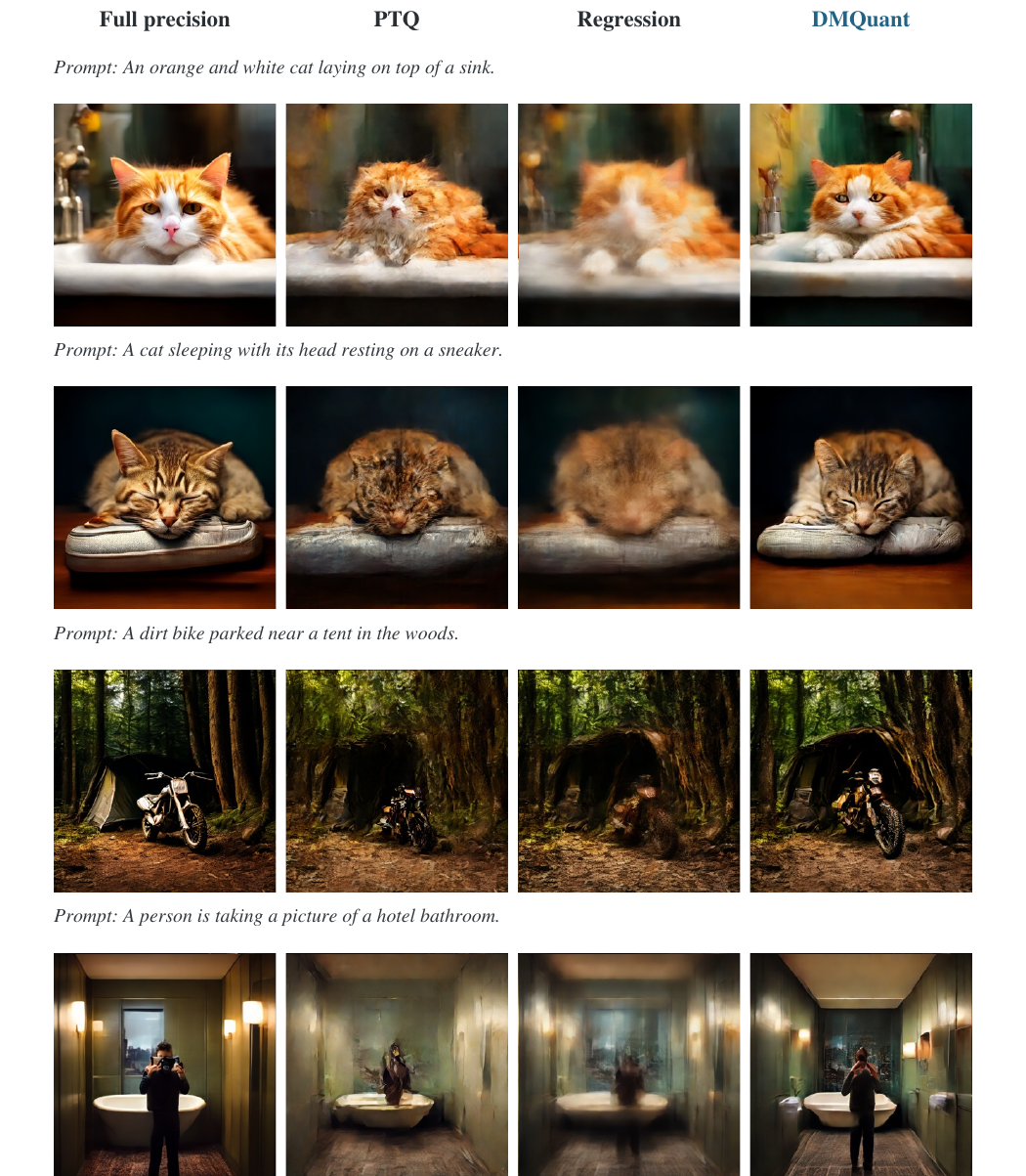}
\caption{Additional PixArt-OneStep examples with OrbitQuant W2A4. The rows show two cat scenes, a motorcycle in a forest, and a mirror scene. DMQuant produces recognizable subjects and sharper structures across these scenes. Regression is the MSE objective control.}
\label{fig:qualpixorbit}
\end{figure}

\begin{figure}[!h]
\centering
\includegraphics[width=\linewidth]{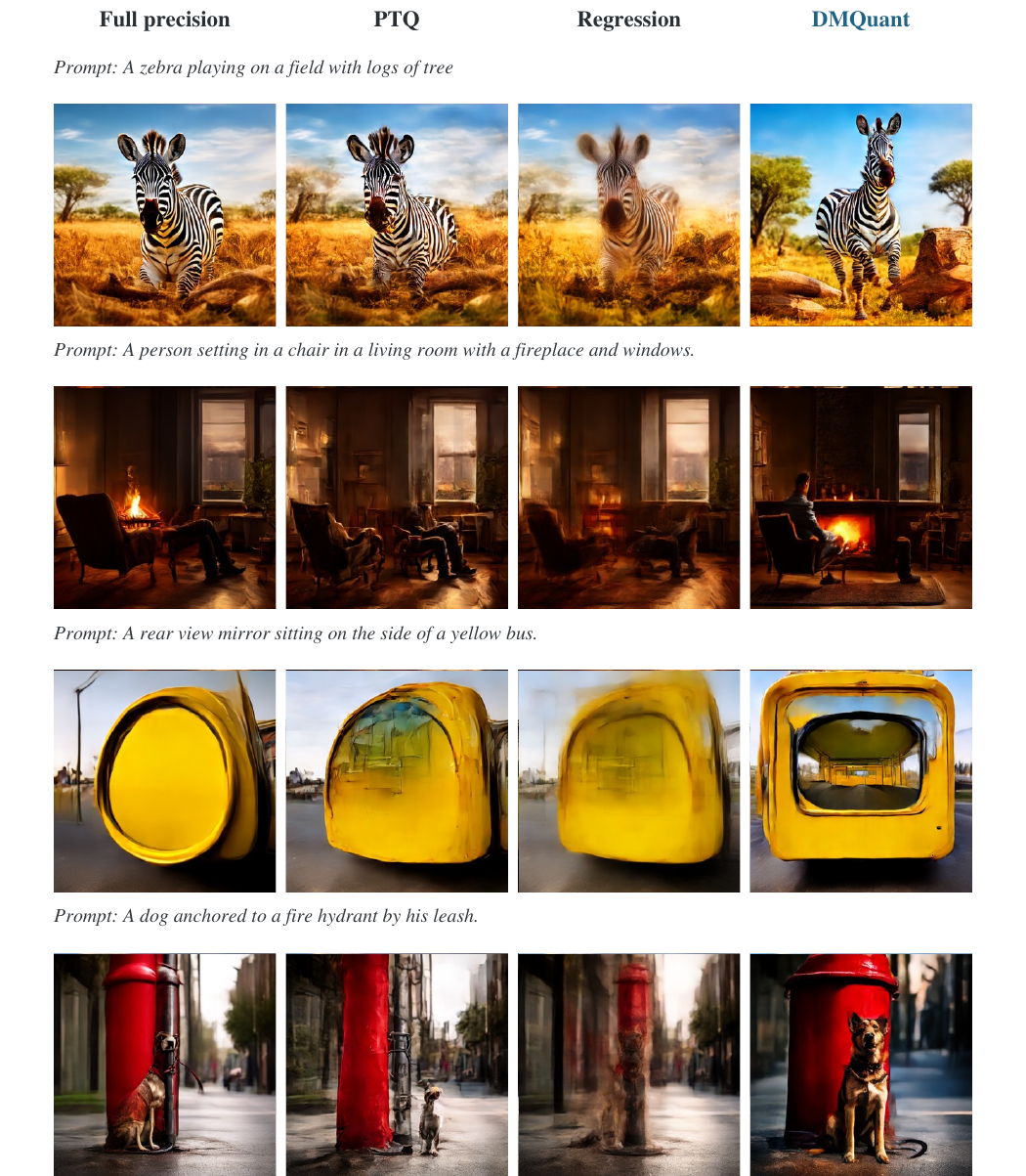}
\caption{Additional PixArt-OneStep examples with SVDQuant W3A4. The zebra, interior, vehicle mirror, and dog examples compare the same quantization representation under Regression and DMQuant. DMQuant recovers stripes, object structure, and scene boundaries.}
\label{fig:qualpixsvd}
\end{figure}

\begin{figure}[!h]
\centering
\includegraphics[width=\linewidth]{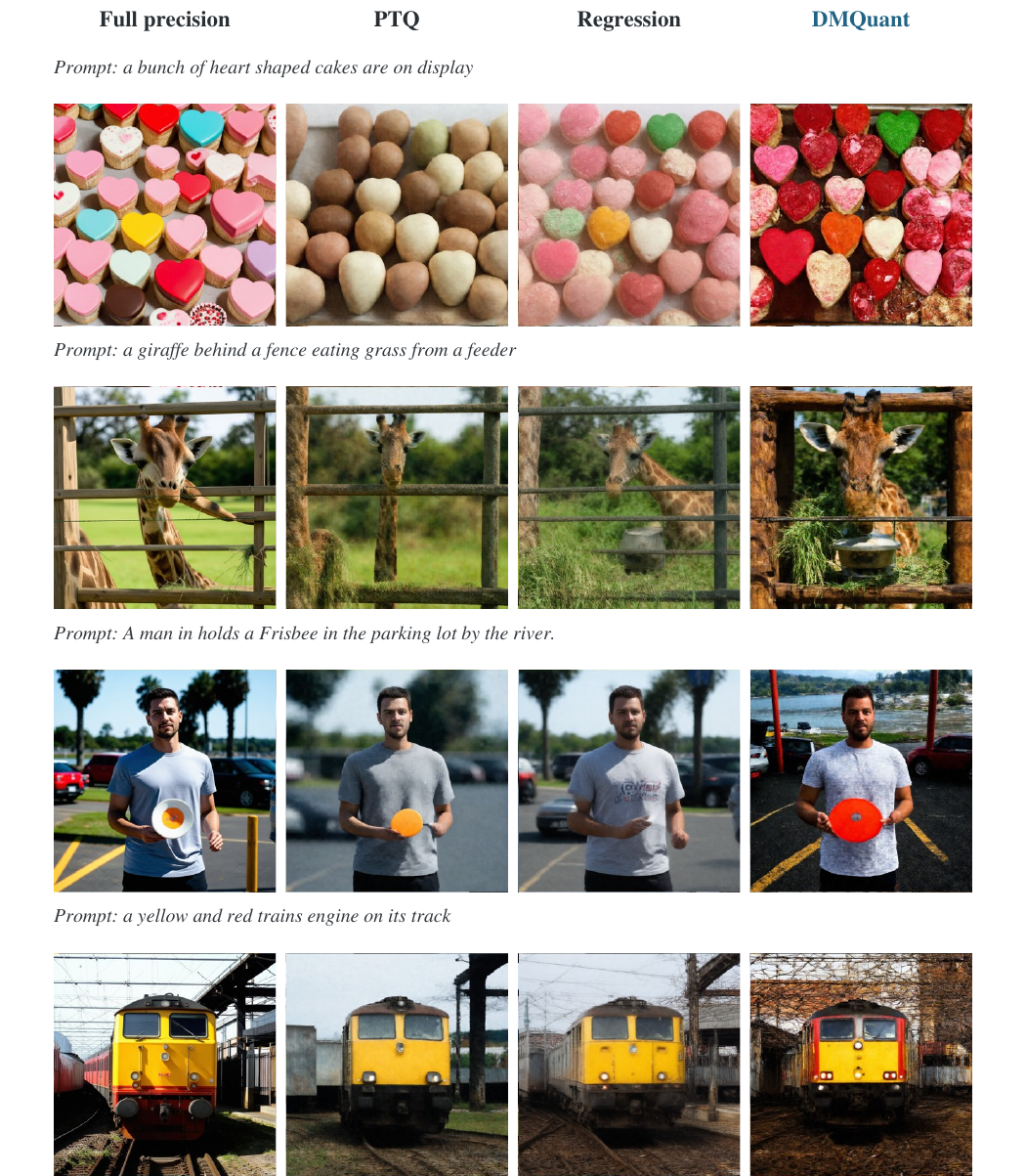}
\caption{Additional SenseFlow-SD3.5-Medium examples with OrbitQuant W2A4. The rows show shaped cakes, a giraffe, a person holding a Frisbee, and a locomotive. Recovery changes textures and appearance while retaining recognizable scene content.}
\label{fig:qualsdorbit}
\end{figure}

\begin{figure}[!h]
\centering
\includegraphics[width=.86\linewidth]{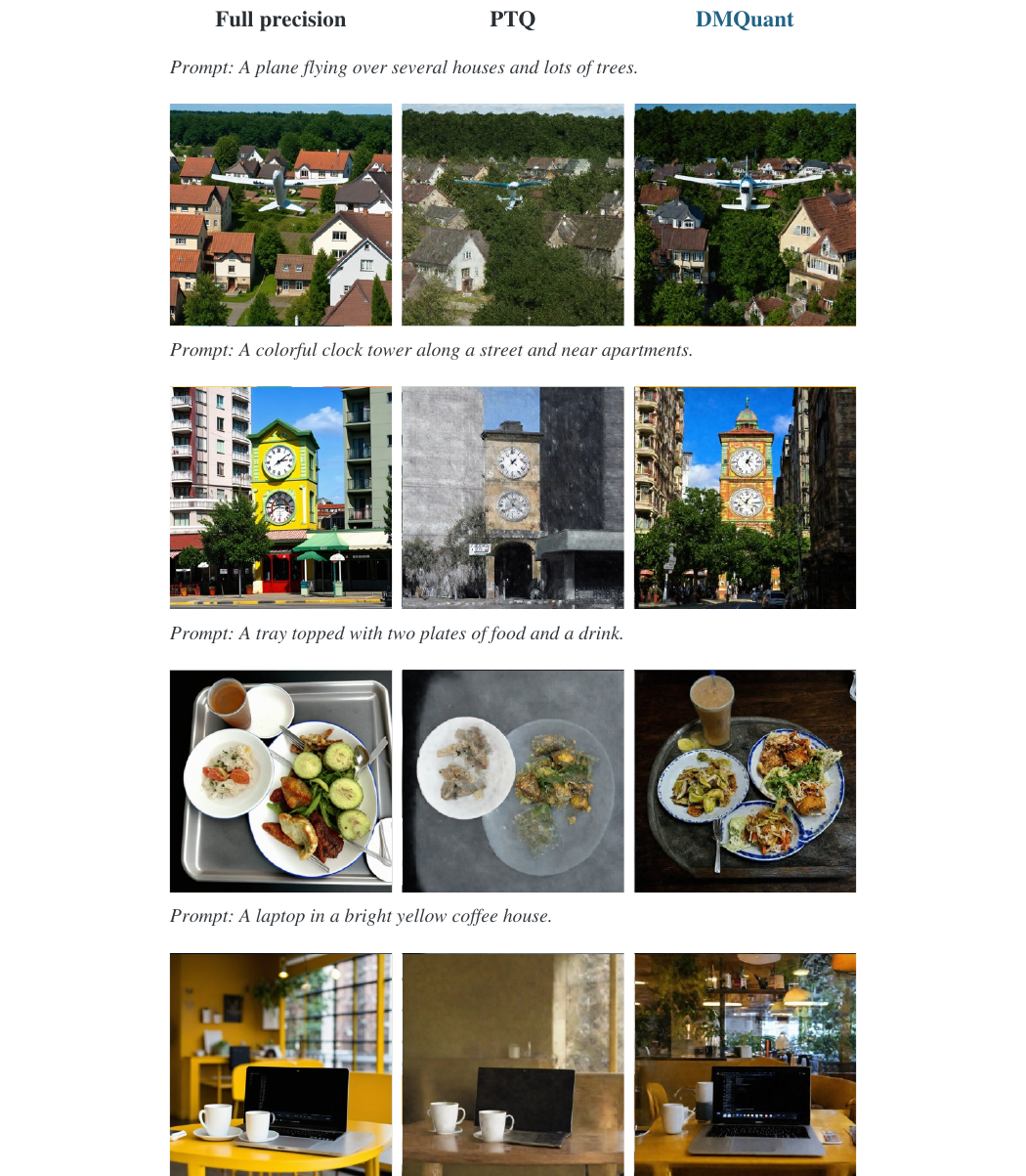}
\caption{Additional SenseFlow-SD3.5-Medium examples with SVDQuant W3A4. The comparisons show buildings and an aircraft, a clock tower, a meal, and a cafe scene. DMQuant restores more distinct structures and surface appearance from the PTQ starting point.}
\label{fig:qualsdsvd}
\end{figure}

Figures~\ref{fig:qualpixorbit}, \ref{fig:qualpixsvd}, \ref{fig:qualsdorbit}, and~\ref{fig:qualsdsvd} show additional subjects and scenes from PixArt-OneStep and four-step SenseFlow-SD3.5-Medium, using OrbitQuant W2A4 and SVDQuant W3A4. Each row displays its original generation prompt. Columns show the reference, PTQ, and recovery results. Regression denotes the MSE objective control.
For video extensions, CoAgent~\cite{coagent2025} highlights planning and verification for cross-shot consistency, adding a temporal dimension to the single-image comparisons presented here.
Counterfactual probes, motivated by CF-VLM~\cite{cfvlm2025}, could further test compositional fidelity.

\clearpage
\clearpage
\clearpage
\paragraph{Broader context.}
\label{sec:broaderconnections}
Correction mechanisms include neuron interventions in LLM-CAS~\cite{llmcas2026}, confidence-triggered revision in Reflective Confidence~\cite{reflectiveconfidence2026}, and targeted robot-policy weight edits~\cite{debugrobots2026}. SR-MCR~\cite{srmcr2026} studies reasoning coherence and visual grounding, while The Illusion of Expertise~\cite{illusion2026} diagnoses persistent domain priors after narrow finetuning. Failure-Driven Workflow Refinement~\cite{failureworkflow2026} models recurring workflow failures. Rational ANOVA Networks~\cite{ran2026} explore structured function parameterization. Dynamic expert routing in DrDiff~\cite{drdiff2025} offers another efficiency mechanism for text diffusion. These directions suggest future studies of correction signals, semantic consistency, and architecture-dependent constraints in low-bit generation. For forensic evaluation, Scaling Laws for Deepfake Detection~\cite{scaledf2025} examines generalization as real-domain and forgery-method diversity increase, suggesting additional tests across recovered generators.

\clearpage

\end{document}